\documentclass{bvm}
\begin{document}
\selectlanguage{english}
\newcommand{\bvmLingbotCell}[2]{#1\,{\color[gray]{0.35}(#2)}}
\title{Radiomics Fusion with LingBot-Vision for Clear Cell Renal Carcinoma Classification}
\titlerunning{Radiomics Fusion with LingBot-Vision}
\author{Yuan Liang\inst{1,3}, Sourav Bhattacharjee\inst{2}, and Abraham Campbell\inst{3}}
\authorrunning{Liang et al.}
\institute{\inst{1}Research Ireland Centre for Research Training in Machine Learning\\
\inst{2}School of Veterinary Medicine, University College Dublin, Dublin, Ireland\\
\inst{3}School of Computer Science, University College Dublin, Dublin, Ireland}
\email{yuan.liang@ucdconnect.ie}
\maketitle

\begin{abstract}
We evaluated radiomics as a supplement to frozen LingBot-Vision features for CT classification of clear cell renal cell carcinoma against other renal histologies. Four configurations combined axial or multiplanar sampling with compact or full-dimensional descriptors, each with matched image-only and fusion classifiers trained using eight seeds. The cohorts included 237 training, 99 validation, 60 internal test and 111 external patients. Radiomics-only logistic regression and a frozen three-dimensional ResNet18 served as references. Radiomics increased mean area under the receiver operating characteristic curve (AUC) in all four configurations on both evaluation cohorts. Fusion using 36 multiplanar slices and full-dimensional features (MP36/raw) had the highest observed internal test AUC, 0.801 versus 0.735 without radiomics. Its external AUC was 0.855 versus 0.804. Average precision (AP) also favored MP36/raw concatenation over image-only LingBot on both cohorts, while scalar gating provided no consistent gain. Permutation showed that the combined classifier used both input branches, with greater dependence on image features. Radiomic attribution highlighted texture and intensity measurements. These findings support radiomics as a supplement to frozen LingBot features and connect the fusion score to quantifiable tumor appearance.

\end{abstract}

\section{Introduction}
Quantitative CT analysis describes variation within a renal mass that may assist histological characterization. Texture studies have demonstrated differences between clear cell and papillary cancers~\cite{0000-deng-texture}, and radiomic classification of clear cell renal cell carcinoma (ccRCC) has been evaluated externally~\cite{0000-budai-ct}. Such approaches address the overlap in CT enhancement patterns across renal tumor types~\cite{0000-kim-ct}. ccRCC is the most common RCC subtype within a heterogeneous group of renal neoplasms~\cite{0000-who2022}. Histology informs tumor classification, while stage, grade and performance status remain important in prognostic assessment~\cite{0000-patard}.

LingBot-Vision was developed for dense spatial perception, with masked boundary modeling as part of its self-supervised pretraining~\cite{0000-lingbot}. Its emphasis on image structure motivates examining these features on renal CT. In a frozen deployment, the pretrained representation remains fixed and a small classifier learns the relationship with histology. The CT sampling scheme and the representation supplied to that classifier then become important design choices.

Radiomics provides a second description of the tumor through predefined intensity, geometry and texture measurements~\cite{0000-pyradiomics,0000-ibsi}. These measurements can be appended to a learned image vector without updating the encoder. Their value can be tested by removing radiomics from an otherwise matched classifier. Repeating this comparison across sampling and representation choices asks whether the observed benefit is specific to one image pipeline. A radiomics-only model provides a separate reference for the value of retaining the image branch.

We therefore cross two slice-sampling schemes with two feature representations and compare LingBot with and without radiomics. Logistic regression and a frozen three-dimensional (3D) model provide quantitative and volumetric references. A scalar-gated comparator tests input-dependent branch weighting, while permutation and feature attribution examine how direct concatenation uses both inputs.

\section{Materials and methods}
\subsection{CT cohorts and sampling}
The internal cohort comprised 396 patients derived from KiTS23~\cite{0000-kits23,0000-kits19}, with fixed patient-level training, validation and test partitions of 237, 99 and 60. Approximately 70\% of each partition had ccRCC. The negative class comprised the other included renal histologies, including non-RCC diagnoses. External evaluation used 111 patients, approximately 77\% with ccRCC, combining RCC-AID v2.0.0~\cite{0000-rccaid-paper,0000-rccaid-data}, derived from TCGA-KIRC, TCGA-KIRP and TCGA-KICH~\cite{0000-tcga-kirc,0000-tcga-kirp,0000-tcga-kich}, with additional TCGA-KIRC cases. The additional CT images originated from The Cancer Imaging Archive~\cite{0000-tcia}, with tumor segmentations from the BAMF AIMI annotation resource~\cite{0000-bamf-aimi}. Existing masks were used throughout. Internal masks were STAPLE consensus masks~\cite{0000-staple} where available, otherwise the first available annotation.

Tumor masks defined the sampling extent and radiomic region. The inherited CT cache was resampled to a 1\,mm grid and clipped to $[-150,200]$ HU. For encoder input, these cached values were mapped using a fixed $[-200,300]$ HU window, replicated into three grayscale channels and normalized with ImageNet constants. The later window did not recover values removed by the earlier clipping. A cube centered on the tumor bounding box used the largest tumor extent with a 10\,mm margin on each side. Slices covered this physical field of view and were resized to $448\times448$ pixels without central cropping or augmentation. We sampled either 24 evenly spaced axial positions across the tumor extent (A24), or 12 positions in each of three orthogonal planes (MP36).

\subsection{Slice descriptors and radiomic measurements}
\begin{figure}[b]
\centering
\includegraphics[width=\textwidth]{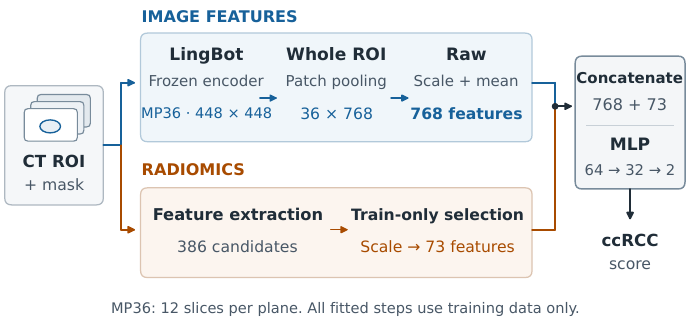}
\caption{MP36/raw concatenation pipeline. Frozen LingBot encodes 36 slices from three orthogonal planes. Whole-region patch pooling, training-fitted scaling and slice averaging produce 768 image features, concatenated with 73 radiomic features. Matched image-only classifiers omit radiomics.}
\label{0000-fig-workflow}
\altText{Thirty-six CT slices, twelve per plane, enter frozen LingBot. Whole-region patch pooling gives thirty-six 768-dimensional vectors, which are standardized using training statistics and averaged without PCA. The 768 image features and 73 training-selected radiomic features enter an MLP classifier.}
\end{figure}

We used the released LingBot-Vision Base ViT-B/16 encoder, which produces 768-dimensional patch features~\cite{0000-lingbot}. All pretrained weights remained frozen. For each slice, final-layer patch features were averaged with weights proportional to valid CT area within each patch. This whole-region readout included the cropped image context rather than selecting only tumor patches. Class and register tokens were not used. Figure~\ref{0000-fig-workflow} summarizes the two feature paths and their fusion.

The four configurations crossed A24 or MP36 sampling with either 32 principal components (PCA32) or the original 768 features. PCA was fitted without whitening to training MP36 slice descriptors, followed by training-set component standardization. A separate training scaler was used for the original features. The fixed transformations were shared with A24, and equal averaging across slices produced one image vector per patient.

PyRadiomics~\cite{0000-pyradiomics} extracted 386 candidate shape, intensity and texture features from the original CT and Laplacian-of-Gaussian images at 1, 2 and 3\,mm scales, using a 25\,HU bin width. Feature definitions are largely aligned with the Image Biomarker Standardization Initiative (IBSI)~\cite{0000-ibsi}. Training-only selection required ICC(3,1)$\geq0.75$ on 160 patients with three annotations. On all 237 training patients, features below the 20th percentile of median absolute deviation (MAD) were removed, Pearson correlations above 0.95 in absolute value were pruned, and average-linkage clustering of $1-|r|$ at 0.2 retained the highest-MAD representative per cluster. The resulting 73 features were standardized on training data. The image and radiomics vectors were concatenated and passed to a multilayer perceptron (MLP) with 64- and 32-unit GELU hidden layers and a two-class output. Matched image-only models removed the radiomics inputs while retaining the remaining pipeline.

\subsection{Fusion models and reference classifiers}
Each LingBot configuration used eight seeds with and without radiomics. AdamW used a learning rate of $10^{-3}$, zero weight decay, dropout 0.1, batch size 16 and gradient clipping at 1. Class-weighted cross-entropy and early stopping retained each seed's earliest best validation-AUC checkpoint. Mean validation AUC across seeds selected the sampling and representation jointly from the four candidates, without retraining on combined training and validation data.

An exploratory MP36/raw comparator used two patient-specific scalar sigmoid gates, $g=2\sigma(W[r,v]+b)$, to scale radiomics $r$ and image features $v$ into $[g_r r,g_v v]$ before the same MLP. Zero-initialized $W$ and $b$ gave unit gates. Classifier initialization and training matched concatenation for each seed, without extra hyperparameter search. Gating added 1,684 parameters to the 56,034-parameter classifier.

The traditional radiomics-only comparator was L2-regularized logistic regression (LR) with balanced class weights. Validation selected the inverse regularization strength from six values of $C$ between $10^{-3}$ and $10^2$.

As a volumetric reference, MedicalNet-pretrained ResNet18 with shortcut A~\cite{0000-med3d} was frozen, including its normalization statistics. Tumor-centered crops with 10\,mm context were mapped from $[-200,300]$ HU to $[-1,1]$ and resized to $128^3$ voxels. Global pooling produced 512 features, standardized on training data and classified by an MLP, alone or with radiomics. Each arm selected one shared profile by mean best validation AUC across eight seeds. The learning-rate, weight-decay and dropout tuples were $(10^{-3},0,0.1)$, $(3\times10^{-4},0,0.1)$ and $(3\times10^{-4},10^{-3},0.3)$. This search differed from the fixed LingBot classifier setting.

\subsection{Performance and input-dependence analyses}
Internal test AUC was the primary endpoint. Average precision (AP) was an exploratory secondary endpoint for MP36/raw concatenation, matched image-only LingBot, LR and gated fusion on both cohorts. With ccRCC positive, AP summed precision weighted by recall increments without interpolation. Each neural model's metric was computed separately before averaging across all eight seeds. LR used one deterministic fit. Percentile 95\% confidence intervals (CIs) used 10,000 class-stratified patient bootstrap resamples, with identical draws across models and seeds for each metric, including paired comparisons. These fixed-model intervals excluded training and selection uncertainty. No ensemble predictions were used. AP was compared within cohorts because precision depends on class prevalence. MP36/raw was highlighted descriptively after test inspection.

For all eight MP36/raw concatenation models, grouped permutation quantified the change in AUC after shuffling image features or radiomics across patients~\cite{0000-permutation}. Features within a group moved together, and each analysis used 100 permutations per seed. Radiomic feature attributions were computed with permutation SHAP~\cite{0000-shap} and integrated gradients (IG)~\cite{0000-ig}. Both explained the positive-minus-negative logit with image features fixed, using the same 32 training reference patients. SHAP used 32 forward/reverse permutations in each of two replicates. IG used 64/128-point Gauss--Legendre integration, increased to 512 points when needed for convergence and completeness. Global importance was the mean absolute attribution over evaluation patients. Spearman correlation compared feature rankings within each seed. No attribution values were used for feature selection or model fitting.

\section{Results}
\subsection{Radiomics gains across LingBot configurations}
Every matched LingBot comparison favored fusion in mean AUC, on both the internal test and external cohorts (Table~\ref{0000-tab-performance}). Internal increments ranged from 0.066 to 0.106 across the two sampling schemes and two feature representations. MP36/raw fusion had the highest observed internal test AUC, increasing from 0.735 without radiomics to 0.801 with radiomics. Its external AUC was 0.855, while A24/raw fusion led externally.

The MP36/raw fusion point estimates exceeded both frozen 3D variants on both cohorts and LR internally. External LR performance remained close, with an AUC of 0.860.

For MP36/raw, gating reduced internal AUC in every seed. The mean paired difference was $-0.045$ (95\% CI $-0.082$ to $-0.014$), while the external difference was $+0.007$ (95\% CI $-0.008$ to $+0.022$).

AP gave the same internal model ordering as AUC. For concatenation, image-only LingBot, LR and gated fusion, respectively, internal AP was 0.880, 0.838, 0.842 and 0.860. Corresponding external values were 0.953, 0.922, 0.956 and 0.954.

\begin{table}[t]
\caption{AUC with patient-bootstrap 95\% CI in parentheses. Neural estimates are means across all eight seeds. LingBot fusion uses concatenation unless marked gated. Bold identifies the model with the highest mean internal test AUC and its internal AUC. LR is a deterministic fit. R denotes radiomics.}
\label{0000-tab-performance}
\centering
\begin{tabular*}{\textwidth}{@{\extracolsep{\fill}}llcc@{}}
\hline
Model & R & Internal test ($n=60$) & External ($n=111$) \\
\hline
\noalign{\vskip 2pt}
\multicolumn{4}{@{}l}{\emph{Frozen LingBot}} \\
\multirow{2}{*}{A24/PCA32} & No & \bvmLingbotCell{0.654}{0.497--0.799} & \bvmLingbotCell{0.728}{0.625--0.822} \\[1pt]
 & Yes & \bvmLingbotCell{0.760}{0.619--0.884} & \bvmLingbotCell{0.833}{0.757--0.900} \\[4pt]
\multirow{2}{*}{A24/raw} & No & \bvmLingbotCell{0.643}{0.492--0.787} & \bvmLingbotCell{0.800}{0.727--0.866} \\[1pt]
 & Yes & \bvmLingbotCell{0.741}{0.594--0.874} & \bvmLingbotCell{0.864}{0.794--0.925} \\[4pt]
\multirow{2}{*}{MP36/PCA32} & No & \bvmLingbotCell{0.679}{0.509--0.835} & \bvmLingbotCell{0.769}{0.668--0.861} \\[1pt]
 & Yes & \bvmLingbotCell{0.777}{0.631--0.899} & \bvmLingbotCell{0.841}{0.764--0.907} \\[4pt]
\multirow{2}{*}{\textbf{MP36/raw}} & No & \bvmLingbotCell{0.735}{0.584--0.868} & \bvmLingbotCell{0.804}{0.704--0.889} \\[1pt]
 & \textbf{Yes} & \bvmLingbotCell{\textbf{0.801}}{0.667--0.914} & \bvmLingbotCell{0.855}{0.783--0.915} \\[4pt]
MP36/raw gated & Yes & \bvmLingbotCell{0.756}{0.625--0.871} & \bvmLingbotCell{0.861}{0.793--0.918} \\[4pt]
\noalign{\vskip 2pt}
\multicolumn{4}{@{}l}{\emph{Frozen 3D reference}} \\
\multirow{2}{*}{ResNet18} & No & \bvmLingbotCell{0.591}{0.459--0.720} & \bvmLingbotCell{0.619}{0.521--0.714} \\[1pt]
 & Yes & \bvmLingbotCell{0.693}{0.538--0.834} & \bvmLingbotCell{0.762}{0.666--0.849} \\[4pt]
\noalign{\vskip 2pt}
\multicolumn{4}{@{}l}{\emph{Radiomics only}} \\
LR & Yes & \bvmLingbotCell{0.751}{0.590--0.893} & \bvmLingbotCell{0.860}{0.781--0.928} \\[1pt]
\hline
\end{tabular*}
\end{table}

\subsection{Image dependence and radiomic feature attribution}
\begin{figure}[b]
\centering
\includegraphics[width=\textwidth]{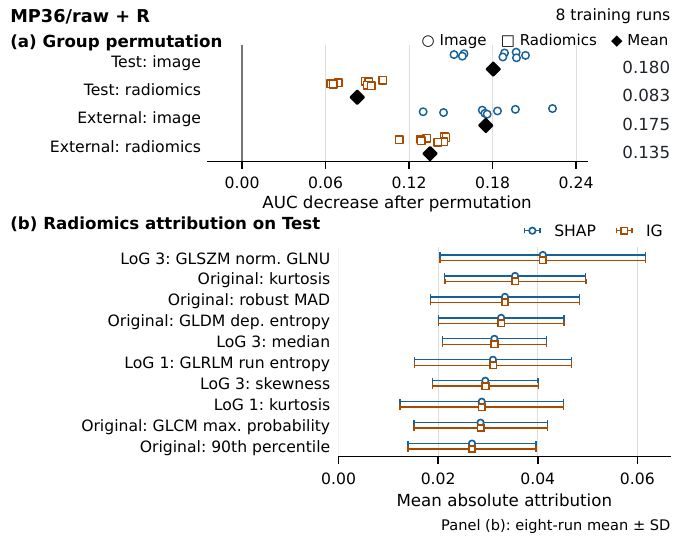}
\caption{Interpretability of the MP36/raw concatenation model. (a) Circles represent image permutation and squares radiomics permutation. Open markers show all eight training runs, each averaged over 100 permutations. Black diamonds below the points show the eight-run means, labeled at right. (b) Ten Test features ranked by the average of mean absolute SHAP and IG attribution, with sample standard deviation (SD) across eight seeds. LoG numbers are filter widths in mm. GLNU is gray-level nonuniformity and MAD is mean absolute deviation. Neither panel shows patient CIs.}
\label{0000-fig-explanations}
\altText{Interpretability results for MP36/raw concatenation. Four rows retain all eight training-run points, with black mean diamonds below them and numeric means at right. Mean AUC decreases for image and radiomics permutation are 0.180 and 0.083 on internal test, and 0.175 and 0.135 externally. The lower panel compares closely aligned SHAP and integrated-gradient radiomic rankings with seed standard deviations.}
\end{figure}

MP36/raw concatenation was sensitive to disruption of either input branch (Fig.~\ref{0000-fig-explanations}a). Every seed showed a larger mean AUC decrease after image permutation than after radiomics permutation on both cohorts. The four group means are labeled directly in the figure. Within the radiomics branch, SHAP and IG gave closely aligned feature rankings, with mean within-seed Spearman correlations of 0.9999 on both cohorts.

The radiomic descriptors emphasized texture organization and intensity distribution (Fig.~\ref{0000-fig-explanations}b). Normalized gray-level nonuniformity from the 3\,mm Laplacian-of-Gaussian (LoG) image led the displayed test ranking. This gray-level size-zone matrix measurement describes the distribution of connected-region counts across gray levels in the filtered image~\cite{0000-pyradiomics,0000-ibsi}. Kurtosis and robust mean absolute deviation added descriptions of intensity shape and dispersion.

\section{Discussion}
Radiomics increased AUC point estimates across both sampling schemes and representations, with concordant AP gains for MP36/raw. The benefit therefore extended beyond one image configuration, although the comparison includes the larger classifier input of fusion. The tested scalar gates lowered both internal metrics and yielded little external change, supporting direct concatenation under the evaluated settings.

LR remained competitive externally. Its AP was marginally higher than either fusion variant, whereas gating had the highest AUC among the four AP-evaluated models. These small ranking differences leave the main finding unchanged: radiomics complemented LingBot, but fusion did not consistently outperform radiomics alone.

Permutation distinguished input use from the benefit of adding a branch. The greater response to image shuffling showed that learned features retained a substantial role in the combined classifier. SHAP and IG characterized the radiomic contribution through texture organization and intensity dispersion. Together, these analyses describe how MP36/raw concatenation combines image information with measurable tumor properties.

The small internal test cohort and prior examination of held-out data limit generalization beyond this development setting. Differences in CT acquisition, phase and cohort composition may also change the value of fusion.

Frozen LingBot features and radiomics offered complementary inputs for CT-based renal mass characterization. Matched comparisons and attribution analyses connect discrimination with interpretable tumor measurements, motivating further evaluation of this combination as quantitative support for renal imaging assessment.

\printbibliography
\end{document}